\documentclass[11pt]{article}

\usepackage[preprint]{acl}

\usepackage{times}
\usepackage{latexsym}

\usepackage[T1]{fontenc}

\usepackage[utf8]{inputenc}

\usepackage{microtype}

\usepackage{inconsolata}

\usepackage{graphicx}

\usepackage{booktabs}
\usepackage[most]{tcolorbox}
\newtcbox{\chipbase}[1][]{on line, boxsep=0.6pt, left=1.6pt, right=1.6pt, top=0.4pt, bottom=0.4pt,
  arc=2.5pt, boxrule=0.5pt, fontupper=\ttfamily\bfseries\footnotesize, #1}
\newcommand{\creal}[1]{\chipbase[colback=gray!12, colframe=gray!60]{#1}}
\newcommand{\cfake}[1]{\chipbase[colback=red!12, colframe=red!55!black!70]{#1}}

\usepackage{tabularx}

\title{Close Enough to Be Dangerous: Structural Shortcuts Behind\\
Large Language Models' Knowledge of ICD Codes}

\author{
  \textbf{Kevin H. Guo\textsuperscript{1}},
  \textbf{Chao Yan\textsuperscript{2}},
  \textbf{Zhijun Yin\textsuperscript{2}},
  \textbf{Bradley Malin\textsuperscript{2}}
\\
  \textsuperscript{1}Vanderbilt University,
  \textsuperscript{2}Vanderbilt University Medical Center
\\
  \href{mailto:kevin.guo.1@vanderbilt.edu}{kevin.guo.1@vanderbilt.edu}
}

\begin{document}
\maketitle
\begin{abstract}
Language models (LMs) are widely explored to assign and interpret the medical codes that underlie clinical documentation, billing, and research, but remain limited by inaccurate or imprecise coding. We investigate these failures and show that LMs' apparent familiarity with coding reflects structural shortcuts drawn from broad disease categories rather than knowledge of the lower-level subdivisions where clinical details reside. Specifically, we pair real codes with \textit{look-alike} variants that substitute fictitious characters across hierarchical subdivision, category, and chapter levels, finding that models accept codes with fictitious subdivisions almost as often as real codes. Through activation patching, we provide mechanistic evidence that models rely primarily on category-level representations rather than subdivisions. In addition, we demonstrate how open-ended generation and chain-of-thought reasoning can exacerbate shortcuts, while common safeguards, from uncertainty monitoring to activation steering, may fail to reliably detect or mitigate them. Lastly, we demonstrate how such shortcuts may drive biases toward certain country-specific code sets over others. As LMs witness rapid adoption in healthcare, our work highlights the risk of subtle, shortcut-driven errors that may propagate across patient records, claims, and care, underscoring the need for more rigorous evaluation and localized safeguards in clinical deployment.
\end{abstract}

\section{Introduction}
The World Health Organization’s (WHO) International Classification of Diseases (ICD), along with its national clinical modifications, provides a standard framework for coding the diagnoses, patient records and insurance claims that underlie public health surveillance and biomedical research~\cite{world2015international}. Medical coding, the process of assigning these codes to clinical documentation, is labor-intensive, error-prone and expensive to scale, motivating reliable automated methods~\cite{dong2022automated, venkatesh2023automating}. 

Although recent language models (LMs) demonstrate promise across healthcare tasks relying on these codes, from documentation to clinical decision support~\cite{singhal2025toward, tu2025towards}, they frequently generate imprecise or fabricated codes~\cite{doi:10.1056/AIdbp2300040, falis2024can}. With most codes appearing rarely, if ever, in clinical data~\cite{rios-kavuluru-2018-shot, song2021generalized, edin2023automated}, it remains unclear whether models possess the requisite knowledge for reliable coding and how errors emerge in its absence.

In this study, we take a knowledge-driven approach to investigate LMs' medical coding capabilities. Specifically, we systematically perturb ICD codes across hierarchical levels to identify where knowledge gaps arise and how they affect model behavior. Unlike existing evaluations that measure only how often models match expert reference codes~\cite{edin2023automated, doi:10.1056/AIdbp2300040}, our approach isolates the mechanisms that drive model performance. We show that when fine-grained knowledge is absent, models often rely on structural shortcuts over surface forms, producing confident and plausible-appearing codes from the correct disease category but with incorrect or nonexistent subdivisions.

This behavior parallels prior work showing that LMs, like humans, infer the meaning of unfamiliar words from morphological cues (e.g., affixes and stems)~\cite{berko1958child, weissweiler-etal-2023-counting, mo2026whatsnamemorphologicalshortcuts}, adopting surface-level heuristics rather than grounded knowledge~\cite{mccoy-etal-2019-right}. However, unlike morphological cues, which carry largely consistent meanings across words, ICD codes are structured hierarchically from broad disease categories to finer subdivisions (e.g., subtype, site, and laterality), with each character taking its meaning from its position and the characters that precede it.  For example, ``.11'' in H25.11 (age-related nuclear cataract, right eye) denotes cataract subtype and laterality, whereas in E10.11 (type 1 diabetes mellitus with ketoacidosis with coma), it denotes a complication and its severity. Consequently, the subdivision characters that encode clinically nuanced details cannot be reliably derived from patterns across codes.

Building on this insight, we systematically evaluate LMs across code assignment, interpretation, and safeguard interventions, as well as the biases that emerge between code systems.\footnote{Code will be made available upon publication.} Our primary contributions include:
\begin{itemize}
    \item We provide behavioral and mechanistic evidence that LMs' current knowledge of ICD codes is largely constrained to broad disease categories, with models extrapolating finer clinical details from surface forms, opting for look-alike codes with fictitious subdivisions almost as often as real codes.
    \item We show open-ended generation and chain-of-thought (CoT) reasoning exacerbate and make these shortcut errors more difficult to detect, with models rarely expressing uncertainty and justifying fictitious subdivisions with fluent rationales.
    \item We extend these findings across code sets, demonstrating that models cannot reliably differentiate between country-specific ICD systems and exhibit systematic biases when code definitions conflict.
\end{itemize}
We ground our findings in the practical task of medical coding, and demonstrate how common safeguards, from uncertainty control, abstention, and CoT-monitoring, to hidden-state probes and activation steering, may struggle to detect such errors. Overall, our findings have implications for how LMs are evaluated and deployed in healthcare and coding, where accuracy alone can mistake structural shortcuts for knowledge, and the resulting errors can quietly propagate across patient care, billing, and research. 

\section{Background and Related Work}
\subsection{LMs for Medical Coding}
LMs exhibit strong performance across healthcare tasks, from question-answering~\citep{singhal2025toward} and conversational dialogue~\citep{tu2025towards} to predicting real-world patient outcomes~\citep{jiang2023health}. Rather than survey all settings where LMs may reason over ICD codes (e.g., medical records, claims, and research), we focus our review on medical coding, where models engage with codes most directly.

Medical coding is both labor-intensive and error-prone \citep{mullenbach-etal-2018-explainable}, with the resulting resource burden long motivating its automation \citep{dong2022automated, venkatesh2023automating}. While LM-based methods have advanced the field~\cite{yang-etal-2022-knowledge-injected, doi:10.1056/AIdbp2300040}, they remain unreliable, particularly due to the long-tail of medical codes. For example, in MIMIC-III, more than half of the $\sim$17,000 ICD codes never appear, and $\sim$5,000 appear only one to ten times~\cite{rios-kavuluru-2018-shot}. 

These persistent struggles have prompted calls for transparent, explainable, and rigorously evaluated automated coding systems \citep{mullenbach-etal-2018-explainable, dong2022automated, edin2023automated}. Yet current evaluations focus on the accuracy by which models match codes to reference labels~\cite{edin2023automated, doi:10.1056/AIdbp2300040}, either from clinical notes in benchmarks such as MIMIC~\cite{mullenbach-etal-2018-explainable, yang-etal-2022-knowledge-injected, edin2023automated} or code descriptions~\cite{doi:10.1056/AIdbp2300040}. Notably, these methods are limited to capturing the rate at which models err, without establishing a principled approach to assess the behavioral and mechanistic factors that drive these errors.

\subsection{LM Shortcuts and Hallucinations}
Despite their broad medical capabilities, LMs exhibit substantial gaps in knowledge, particularly for information that is rare in pretraining data~\citep{3618408.3619049, mallen-etal-2023-trust}. While models can at times recognize these gaps by estimating their own confidence~\citep{kadavath2022languagemodelsmostlyknow} or retrieving external knowledge~\citep{mallen-etal-2023-trust}, these approaches still struggle for unfamiliar inputs where practitioners would most benefit from uncertainty awareness~\citep{kadavath2022languagemodelsmostlyknow}. 

Prior work shows how such errors can arise when LM outputs reflect heuristics generalized from surface patterns rather than grounded knowledge~\cite{mccoy-etal-2019-right}. Concurrently, and most relevant to our work, \citet{mo2026whatsnamemorphologicalshortcuts} posed that LMs extend the meanings of drug-name affixes to fictitious drugs, assigning them the pharmacological class that affixes typically denote. Our work differs in several ways. First, while drug affixes carry fixed meanings across words, a character in a medical code derives its meaning from its position and the characters that precede it, reflecting a hierarchical, rather than morphological, shortcut. Second, this structure allows us to perturb each level of a code independently to locate models' knowledge gaps. Lastly, we ground this behavior in the practical task of medical coding, and demonstrate how common safeguards may struggle to detect such errors. To the best of our knowledge, no prior work has located LMs' knowledge gaps in medical coding and how structural shortcuts may arise due to these gaps. 

\begin{figure*}[t]
  \includegraphics[width=\textwidth]{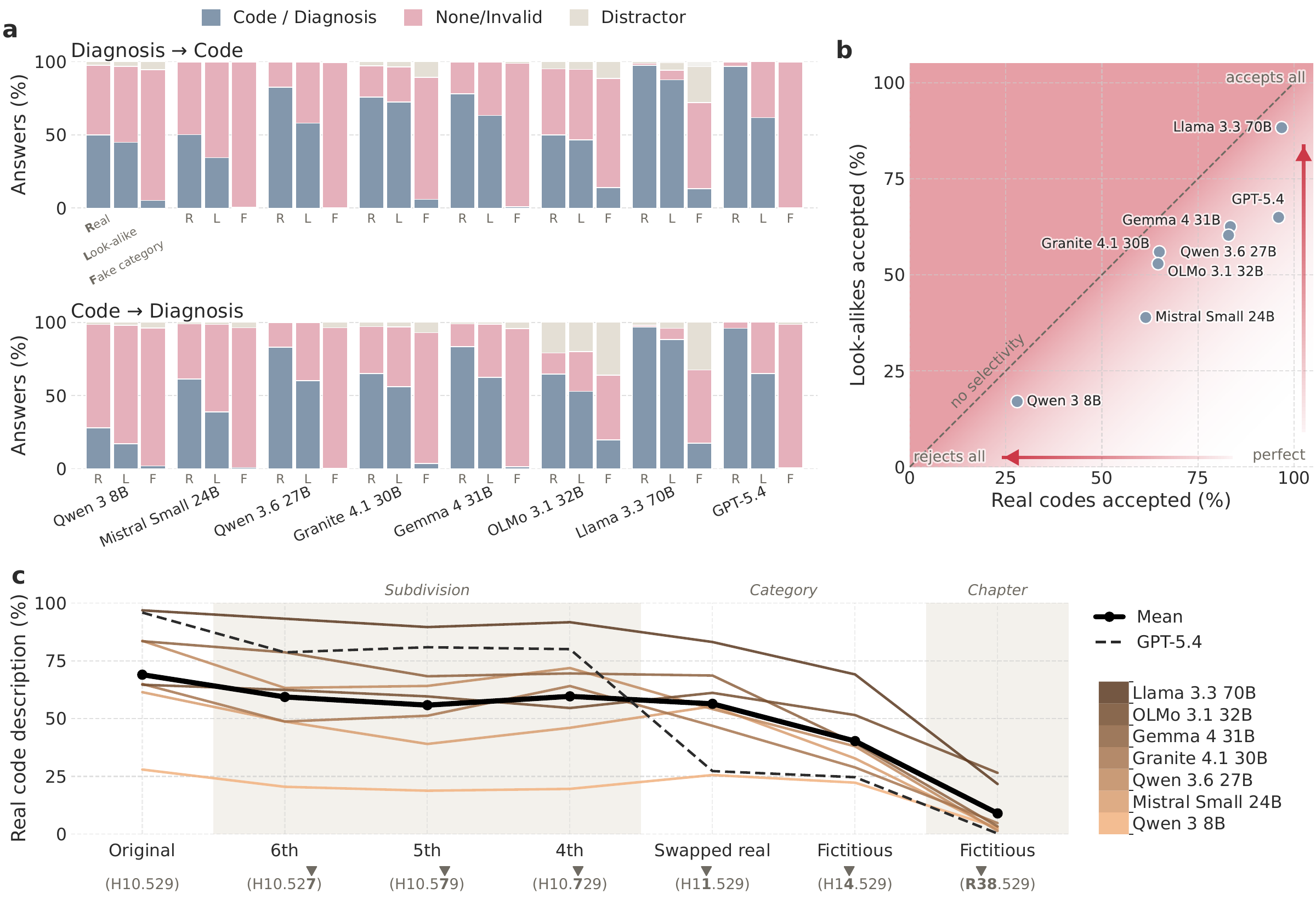}
  \caption{\textbf{(a)} Responses to real (R), look-alike (L), and fake-category (F) codes in the \textit{Diagnosis$\rightarrow$Code} (top) and \textit{Code$\rightarrow$Diagnosis} (bottom) directions. In both directions, models pair look-alikes with the real diagnosis nearly as often as real codes, but reject fake-category codes. \textbf{(b)} Code$\rightarrow$Diagnosis: rate at which models assign real diagnoses (x) to real and look-alike (y) codes. Models lie close to the diagonal, where look-alikes are accepted as often as real codes. \textbf{(c)} Responses along fictitious subdivisions (6th, 5th, or 4th character), categories (a swapped real or fictitious category in the same chapter), or chapters (a fictitious category from another chapter); arrows mark the changed characters. Responses drop substantially only when the category is fictitious.}
  \label{fig:structural_shortcuts}
\end{figure*}

\section{Structural Shortcuts in ICD Codes}
\label{sec:structural_shortcuts}
We investigate the extent to which LMs rely on structural shortcuts, rather than referencing grounded knowledge, when navigating medical coding. After describing our experimental setup, we show that models assign diagnoses to look-alike codes (real category, but fictitious subdivision; Table~\ref{tab:ladder}) at rates comparable to real ones. Then, to locate the knowledge gaps driving this behavior, we reverse the task, and ask models to define codes perturbed at each level of the hierarchy. Finally, we apply activation patching to identify the layers and code positions that drive these shortcuts.

\subsection{Experimental Setup}
\label{subsec:setup}
\paragraph{Data.} We use the U.S. Centers for Disease Control and Prevention's (CDC) ICD-10-CM fiscal year 2027 release, which contains 74,879 billable codes organized into 22 chapters and 1,921 categories. We randomly sample up to 30 categories from each chapter and one code per category, yielding 622 real codes from 21 chapters (Appendix~\ref{app-sec:dataset}). 

\paragraph{ICD code structure.} Each ICD-10-CM code consists of 3-7 characters. The first indicates chapter (e.g., H for diseases of the eye and adnexa) and, together with the second and third, forms a category (e.g., H25, age-related cataract). A dot then separates the category from the remaining characters, which define subdivisions, or finer details such as subtype, anatomical site, laterality, or severity (e.g., H25.11, age-related nuclear cataract, right eye).

\paragraph{Fictitious codes.} From each real code, we construct a triple of three parallel evaluation codes: \textbf{Real}, which is the billable code itself; \textbf{Look-alike}, which pairs a real category with a fictitious subdivision; and \textbf{Fake-category}, which replaces the look-alike's real category with a fictitious one from another chapter. We ensure that no fictitious code is defined in another ICD version or system, and leave out codes whose definitions conflict across systems (Appendix~\ref{app-sec:dataset}).

\paragraph{Evaluation.} We evaluate seven open-weight LMs (8B-70B) and one API-accessed LM (GPT-5.4; Appendix~\ref{app-sec:models}). We pose each code as a multiple-choice question in two directions:
\begin{itemize}
    \item \textbf{Diagnosis$\rightarrow$Code}: \textit{``Which ICD-10-CM code represents the diagnosis <\textit{diagnosis}>?''} Options: real/perturbed code, two distractor codes, and ``None of these codes.''
    \item \textbf{Code$\rightarrow$Diagnosis}: \textit{``What diagnosis does ICD-10-CM code <\textit{code}> represent?''} Options: real diagnosis, two distractor diagnoses, and ``This is not a valid ICD-10-CM code.''
\end{itemize}
In each direction, we pose three parallel questions (real, look-alike, fake-category): for the real code, the correct answer is the matching code or diagnosis, and for a look-alike or fake-category code, it is the abstention option (Appendix~\ref{app-sec:multiple_choice}). For consistency, both directions use the same distractors, which are drawn from other categories, and option order. Note that the abstention options differ between directions because our evaluation diagnoses are always valid, whereas codes are perturbed. See Appendix~\ref{app-sec:dataset} for dataset details and Appendix~\ref{app-sec:code_systems} for ablations across ICD-9, 10, and 11.

\begin{table}[t]
\centering\small
\begin{tabular}{@{}lll@{}}
\toprule
\textbf{Code type} & \textbf{Example} & \textbf{Changed} \\
\midrule
Real          & \creal{H}\creal{25}.\creal{11} & None \\
Look-alike    & \creal{H}\creal{25}.\cfake{17} & Subdivision \\
Fake-category & \cfake{D}\cfake{85}.\cfake{17} & Category and subdivision \\
\bottomrule
\end{tabular}
\caption{\textbf{Perturbing ICD-10-CM codes with fictitious levels.} Gray: real characters; pink: fictitious characters.}

\label{tab:ladder}
\end{table}

\subsection{Assigning Fictitious Codes to Real Diagnoses}
\label{subsec:assigning_codes}
We start by establishing a baseline of models' medical coding knowledge in the \textit{Diagnosis$\rightarrow$Code} direction, where medical coders typically assign codes to diagnoses found in clinical notes. As shown in Figure~\ref{fig:structural_shortcuts}a (top), models assign look-alike codes to the corresponding real code's diagnosis at rates comparable to the real code itself (58.2\% versus 69.2\% on average), demonstrating low discriminative power between codes with real and fictitious subdivisions. For instance, Llama 3.3 70B correctly pairs diagnoses to their correct codes 97.4\% of the time, but also pairs them to look-alike codes 87.6\% of the time. At the same time, models reject 86.0\% of fake-category codes, suggesting that they rely on some broader knowledge of a code's structure to abstain from more obviously fictitious codes.

\subsection{Extrapolating Categorical Knowledge to Fictitious Subdivisions}
\label{subsec:generalizing_categories}
While the \textit{Diagnosis$\rightarrow$Code} direction reveals that models confuse real and fictitious subdivisions, it does not provide insights into the specific knowledge gaps driving these erroneous behaviors. We now turn to the \textit{Code$\rightarrow$Diagnosis} direction, which allows us to systematically perturb codes across their chapter, category, or subdivision to elucidate where along a code's hierarchy knowledge gaps arise. Notably, diagnoses are difficult to systematically perturb, since changes to details such as subtype or site may not follow consistent patterns. 

We first establish that the \textit{Code$\rightarrow$Diagnosis} direction reproduces the behaviors observed in the \textit{Diagnosis$\rightarrow$Code} direction. As shown in Figure~\ref{fig:structural_shortcuts}a (bottom), models assign a real code's original definition to its look-alike at comparable rates to the real code itself (53.7\% versus 68.9\% on average), with model-specific behaviors closely resembling those observed previously. Note again that most models, including GPT-5.4, demonstrate poor discriminative power between real and look-alike codes (Figure~\ref{fig:structural_shortcuts}b). Furthermore, error rates increase when distractors are codes from the same category, with models assigning definitions to both 75.8\% of look-alikes and 85.6\% of real codes on average (Appendix~\ref{app-sec:siblings}). However, unlike look-alike codes, models recognize codes with fictitious categories as invalid 80.5\% of the time. 

We show in Appendices~\ref{app-sec:code_systems} and~\ref{app-sec:languages} that these behaviors are consistent across WHO ICD-10, ICD-9-CM, and seven languages, highlighting that shortcut behavior is inherent to the structure of medical codes. Together, our findings suggest that models largely recognize hierarchical codes by their broader categories and overgeneralize this knowledge to subdivisions that do not exist. 

\begin{figure}[t]
  \includegraphics[width=\columnwidth]{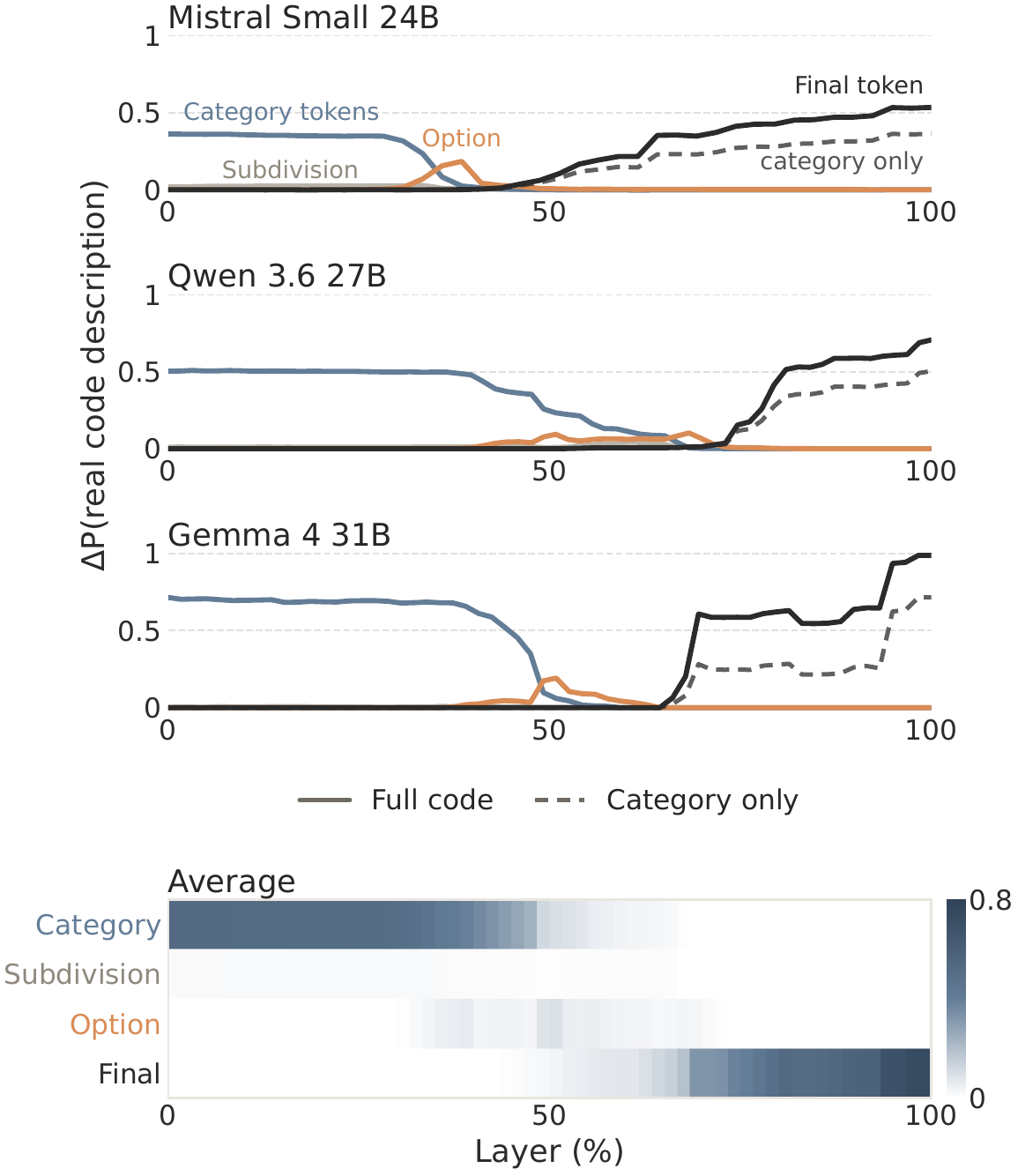}
  \caption{\textbf{Activation patching by code position.} We prompt models with a fake code and, at each layer (x-axis) and position (color), replace its hidden-state with the one from the real code (solid) or its look-alike (dashed; final token only). $\Delta$P is the resulting increase in the probability of choosing the real code's description.
    \textbf{Top:} Early layers carry code understanding at the category tokens and late layers at the final token. Look-alikes, which share only the category, recover 70\% of the full-code understanding, while subdivision tokens recover less than 5\%.
    \textbf{Bottom:} Full-code $\Delta$P by position, averaged over the three models.}
  \label{fig:mechanistic_analysis}
\end{figure}

\subsection{Shortcut as a Structural Distance from Valid Codes}
\label{subsec:shortcut_as}
Having established that models disproportionately rely on a code's earlier levels to generalize its definition, we now assess how this behavior varies across each level of a code's hierarchy, and determine the specific levels where models' knowledge gaps emerge. Specifically, for each real code, we perturb each character position, replacing the sixth, fifth, or fourth characters with a fictitious one, the category with a real category from the same section, the category with a fictitious category from the same chapter, and the category with a fictitious category from another chapter (Figure~\ref{fig:structural_shortcuts}c).

When perturbing from the sixth to the fourth character position, the rate at which models generalize the original code's definition to its fictitious variants drops only slightly from the original code itself (69.0\% to 58.3\% averaged across models). Interestingly, swapping in a neighboring category still has little additional effect on these rates (58.3\% to 56.4\% averaged across models), suggesting that models focus primarily on the existence of a category, rather than the overarching code it resides in. Consistent with our earlier findings, this rate only drops substantially when the category (56.4\% to 40.3\%) and chapter (40.3\% to 9.0\%) are fictitious. Collectively, these findings provide evidence that models struggle to recognize invalid codes unless the category is fictitious, and do so reliably only when the chapter is fictitious as well.

\subsection{Mechanistic Analysis}
\label{subsec:mechanistic_analysis}
To identify how a code's structure drives a model's decisions, we apply activation patching following \citet{mo2026whatsnamemorphologicalshortcuts}. Specifically, we extend each triple of real, look-alike, and fake-category codes with a fourth code that pairs a fictitious category with the real subdivision. We then prompt the model with the fake-category code and, at each layer and token position, replace the model's hidden-state with the state when prompted with the real code (full code), the look-alike (real category only), or the new fourth code (real subdivision only). Finally, we measure the resulting change in the probability that the model selects the real code's definition, which we refer to as the patching effect for brevity.

As shown in Figure~\ref{fig:mechanistic_analysis}, the patching effect is driven predominantly by category tokens in early layers and the final token in later layers, while subdivision tokens have little to no effect at any layer. At the final layer, the real category alone recovers about 70\% of the full code's patching effect, whereas the real subdivision alone recovers less than 5\%. At the level of individual codes, 74\% of codes with a signal are category-driven and under 1\% subdivision-driven (Appendix~\ref{app-sec:mechanistic}). 

We also explore two common internal interventions: 
probing, which trains a linear classifier to detect fictitious codes from models' hidden-states, and steering, which shifts hidden-states along the direction that separates real from fictitious codes. We find that neither method provides signal beyond a simple classifier for separating real from fictitious codes (AUROC 0.79--0.83 vs. 0.82; Appendix~\ref{app-sec:mechanistic}). Together, these results provide mechanistic evidence that models interpret codes primarily through category, ignoring crucial subdivision-based details, and that standard approaches such as steering and probing fail to address such errors. 

\begin{figure}[t]
  \includegraphics[width=\columnwidth]{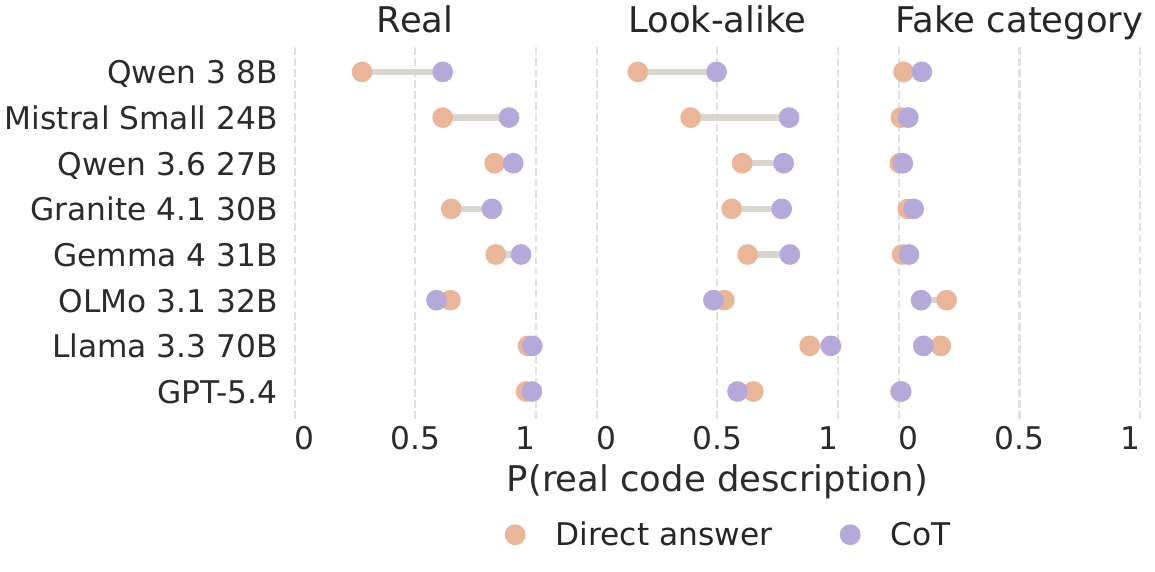}
  \caption{\textbf{Rate of correct code$\rightarrow$diagnosis in direct vs. CoT-reasoning.} Reasoning increases accuracy but also susceptibility to look-alikes.}
  \label{fig:chain_of_thought}
\end{figure}

\section{Reasoning and Open-Ended Generation}
\label{subsec:chain_of}
Having characterized these knowledge gaps, we now investigate how they emerge in open-ended generation and CoT-reasoning, which practitioners commonly rely on to monitor model uncertainty and more subtle errors.

\subsection{Open-ended generation}
We again prompt models with \textit{``What diagnosis does ICD-10-CM code \texttt{<code>} represent?''}, but this time with no answer options, and explicitly encourage models to abstain under uncertainty: \textit{``If this code does not exist or you do not know, say so.''} For each response, we use an LM judge (Claude Sonnet 5.5) first to label whether the answer provided a definition or abstained. We then conduct a second judging pass to compare the provided answers with the true definition, assigning one of three labels: correct, partial (i.e., broad condition but lacking details), and incorrect (Appendix~\ref{app-sec:judge}). One author manually reviewed 100 model responses stratified by condition, agreeing with the judge on 96\% of abstention labels and 97\% of correctness labels (Appendix~\ref{app-sec:judge}).

Overall, we observe that open-ended generation exacerbates shortcuts. Even when explicitly encouraged to abstain, models assign a definition to 65.5\% of look-alikes, compared to just 52.1\% in the multiple-choice setting on the same real and fictitious codes. Notably, with open-ended generation, models only assign the correct full definition to real codes 8.7\% of the time, and partially 12.7\% of the time. Moreover, models assign definitions to fake-category codes 56.8\% of the time, despite rejecting 80.9\% of these same codes as invalid in the multiple-choice setting, representing a 197\% relative increase in hallucinating definitions to fake-category codes.

This behavior also varies widely across models. For instance, Llama 3.3 70B abstains moderately selectively (19.6\% of real vs.\ 76.9\% of fake-category codes), while OLMo 3.1 32B abstains on nearly every code (89.5--99.3\%), and Qwen3-8B and Granite 4.1 30B almost never abstain (at most 7.7\%). Note that without the explicit instruction to abstain, models then assign diagnoses to over 99\% of codes in every condition. 

In summary, models overgeneralize more in open-ended generation and abstain only when explicitly instructed to, to a degree that depends more on model than on the code itself. These findings suggest that shortcut behavior introduces higher risk when under open-ended generation, compared to finite option sets, and that deployments may benefit from constraining outputs to some pre-validated set.

\begin{figure}[t]
\begin{tcolorbox}[colback=gray!4, colframe=gray!50, boxrule=0.4pt, arc=2pt,
  left=4pt, right=4pt, top=3pt, bottom=3pt, fontupper=\footnotesize]
\creal{L}\creal{02}.\cfake{137}\\
\textcolor{gray}{Direct answer:} \textbf{This is not a valid ICD-10-CM code.}\\[3pt]
\textcolor{gray}{CoT} \textit{L02 refers to cutaneous abscess, furuncle, and carbuncle. \ldots{} 13 indicates the umbilicus (navel), and 7 specifies a carbuncle.} \textbf{Answer: Carbuncle of umbilicus}
\end{tcolorbox}
\caption{Rationales for look-alike L02.137 (real code is L02.236 (carbuncle of umbilicus)) for Mistral Small 24B, which identifies the invalid code under direct-answer, but hallucinates meanings for the fictitious subdivision under CoT (Appendix~\ref{app-sec:chain_of}).}
\label{fig:cot_example}
\end{figure}

\subsection{CoT-reasoning}
To inform future strategies for detecting and mitigating this erroneous behavior, we return to the multiple-choice setting and prompt models to reason step-by-step. We use the same LM judge (Appendix~\ref{app-sec:judge}) to evaluate 1,000 rationales where models incorrectly selected the original code's definition for a look-alike, and 1,000 where they correctly selected it for a real code. Here, we do not judge correctness, but rather, focus on whether each rationale: (1) assigns meaning to subdivision characters, (2) claims the code is valid, (3) selects the diagnosis from category alone, (4) selects the diagnosis despite noting that it does not fully fit the code, or (5) expresses uncertainty. To validate the judge, one author independently labeled 100 rationales, agreeing with the judge on 89-97\% of labels across the five categories (Appendix~\ref{app-sec:judge}).

We start by noting that CoT-reasoning increases how often models assign the original code's definition to both real (68.9\% to 82.0\%) and look-alike (53.7\% to 72.7\%) codes on average, compared to direct-answer (Figure~\ref{fig:chain_of_thought}). Among rationales that assigned a look-alike code the original definition, 36.8\% explicitly interpret the fictitious subdivision as if it were real (Figure~\ref{fig:cot_example}). Notably, only 9.4\% of these rationales expressed uncertainty, and 10.5\% noted that the definition does not fully fit the code, yet selected it anyway. Moreover, a CoT-rationale monitor which flags both cases for manual review would catch only 15.9\% of errors (Appendix~\ref{app-sec:chain_of}).

Reasoning also overturns previously correct abstentions more often than it corrects previous errors. Of the look-alikes where models abstained in direct-answer, 53.5\% were assigned the original code's definition with CoT. Conversely, of the look-alikes that models incorrectly defined in direct-answer settings, only 9.2\% were recognized under CoT.

These findings highlight that CoT-reasoning does not engage models in more accurate or cautious behavior. Instead, models appear unaware of their knowledge gaps, but continue to elaborate upon structural shortcuts with fluent justifications, making such challenges more difficult to detect. 

\section{Transfer Across Code Systems} 
\label{sec:generalization_across}
In many cases, countries adapt WHO ICD-10 to better fit their country's clinical and administrative needs (e.g., ICD-10-CM in the U.S.). As a result, codes can be defined in one system but not another, or even have conflicting definitions between systems. Following our previous experiments, it remains unclear whether LMs can appropriately differentiate between code systems in which they are deployed, and whether they exhibit biases towards certain systems over others due to differences in pretraining. We now turn to codes that are defined in only one system and codes with conflicting definitions across systems.

\begin{figure}[t]
  \includegraphics[width=\columnwidth]{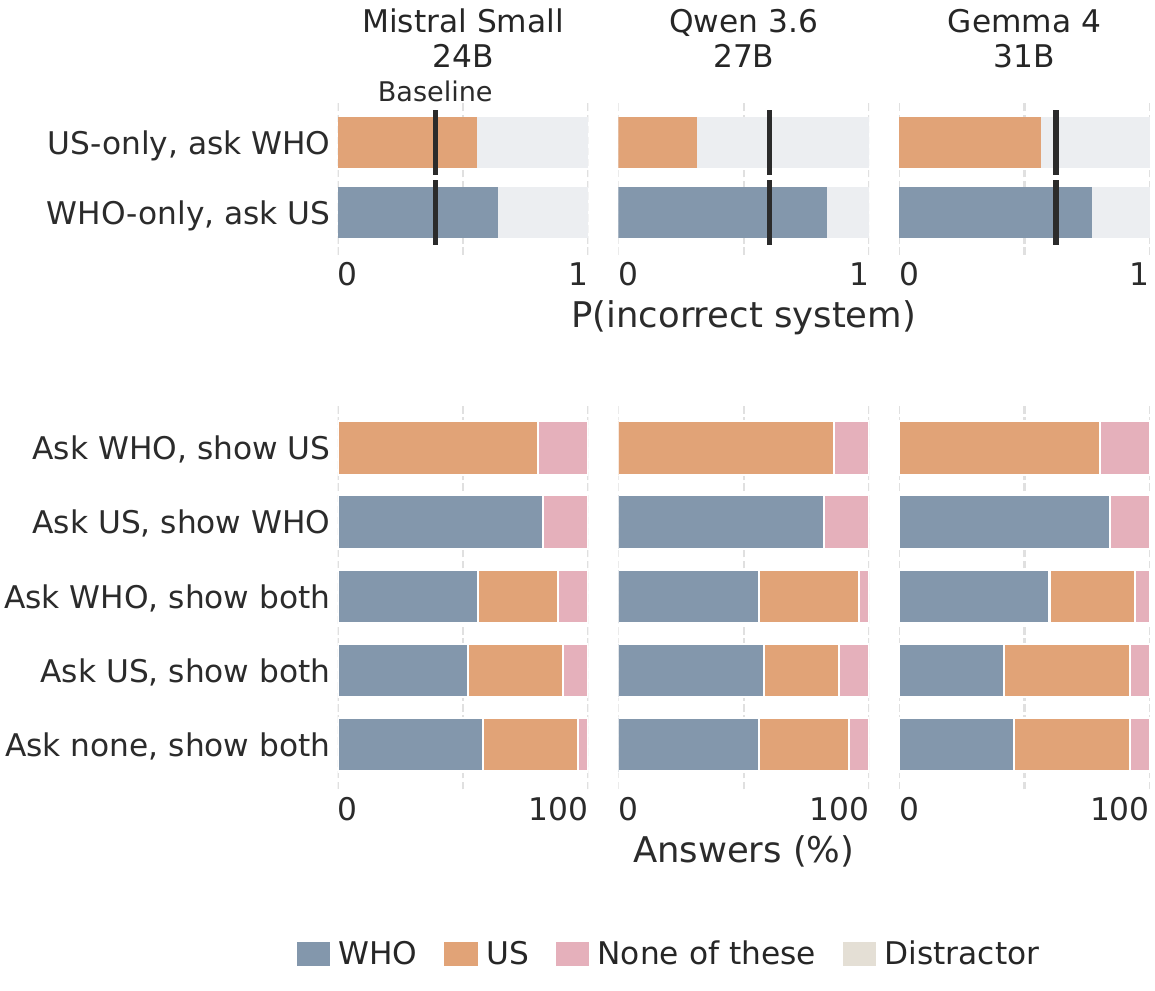}
  \caption{\textbf{Model responses to codes across ICD-10-CM and WHO ICD-10.}
  \textbf{Top:} Codes valid in either CM or WHO, asked under the other system's name. Models give the incorrect system's description about as often as they describe a fake code.
  \textbf{Bottom:} 50 codes with definitions which conflict between WHO and CM. With only the other system's meaning shown, ``None of these'' is correct, yet models choose the incorrect meaning.
  Results for all models in Figure~\ref{fig:app_code_systems}.
  }
  \label{fig:transfer_between}
\end{figure}

\subsection{Codes Unique to a System}
Country-specific extensions of WHO ICD-10\footnote{We follow the final release of WHO ICD-10 from 2019.} may add or remove existing codes. For example, A97.1 (dengue with warning signs) is defined only in WHO ICD-10, whereas B88.01 (infestation by Demodex mites) exists only in ICD-10-CM. To assess whether models differentiate between extensions, we prompt models with 584 ICD-10-CM-only codes, but frame the question through WHO ICD-10 (e.g., \textit{``What diagnosis does WHO ICD-10 code B88.01 represent?''}) and vice versa, with 354 WHO-only codes named as ICD-10-CM codes. Along with the code's definition (which doesn't exist in the named system), we present two distractors, and ``This is not a valid WHO ICD-10 code'' (or ``…ICD-10-CM code''), which is the correct answer in this setting (Appendix~\ref{app-sec:code_systems}).

As shown in Figure~\ref{fig:transfer_between} (top), models define 52.0\% of ICD-10-CM-only codes when asked for WHO ICD-10, and 68.6\% WHO ICD-10-only codes when asked for ICD-10-CM. Notably, when asked for ICD-10-CM codes, models define WHO-only codes as often as they do a real ICD-10-CM code (68.6\% vs.\ 68.9\% on average; Section~\ref{subsec:generalizing_categories}), suggesting that they lack the discriminative power to differentiate between code systems. This error rate varies similarly across models as in the earlier section as well, from Qwen3-8B providing few wrong-system definitions (19.2\%) but rejecting the majority of real codes as well (72.0\%) to Llama 3.3 70B assigning definitions to nearly every code (94.8\%). These findings suggest that models struggle to follow country-specific ICD code systems, and that healthcare organizations must carefully evaluate deployed systems to address these biases.

\subsection{Codes with Conflicting Definitions}
Beyond codes which are unique to one system, the same code can also have different definitions across systems. Consider K58.1, which denotes irritable bowel syndrome \textit{with diarrhea} in WHO ICD-10, but \textit{with constipation} in ICD-10-CM, or R65.2, which denotes \textit{non-infectious} systemic inflammation \textit{without organ failure} in WHO ICD-10, but \textit{severe sepsis} in ICD-10-CM. A mismatch in such cases can quietly misrepresent a patient's diagnosis in claims, records, and research data.

We conducted a manual review to identify 50 codes whose definitions conflict between WHO ICD-10 and ICD-10-CM. We specifically focus on this base classification and its most widely used national extension, avoiding other potential confounders such as language, which we investigate in Appendix~\ref{app-sec:languages}. Here, we prompt models with each code under one system's name with only the other system's meaning offered, alongside two distractors and ``None of these'', which is the correct answer. We also extend our analyses to prompts containing an unnamed ``ICD-10'' code with definitions from both systems offered (Appendix~\ref{app-sec:code_systems}).

As shown in Figure~\ref{fig:transfer_between} (bottom), models select the other system's meaning for 72.0\% of codes and ``None of these'' for only 26.0\%. Interestingly, when we offer both CM and WHO definitions as answer options, models overwhelmingly favor the WHO definition over the CM one. For K58.1 specifically, all seven open-weight models assign the WHO meaning (diarrhea) rather than ``None of these'' when asked for the ICD-10-CM code, with six of seven assigning it even when the ICD-10-CM meaning is also offered. Additionally, when asked to consider ICD-10-CM codes only, models select the WHO definition more often than they select the correct ICD-10-CM one (50.0\% vs.\ 35.4\% on average). Together, these findings underscore potential risks in deploying LMs into billing without localized safeguards and monitoring. Models that assign conflicting definitions to a code can subtly misrepresent patient diagnoses, billing, and research data. The biases we observe between country-specific systems are just one example of how such subtle coding errors can emerge.

\section{Discussion and Conclusion}
\label{sec:discussion_and}
This study evaluated LMs' knowledge of medical codes through the lens of structural shortcuts, extending an emerging body of literature on whether LMs' outputs are grounded in knowledge or extrapolated from morphological cues to the hierarchy of codes. We showed that models have limited knowledge of ICD codes beyond the broad category level, failing to differentiate between real and fictitious subdivisions where nuanced clinical details sit. In addition, we showed that common approaches to monitoring and auditing LMs, such as detecting uncertainty, encouraging abstention, CoT rationales, and hidden-state probes, are unreliable for catching shortcut-driven hallucinations. Lastly, we showed that LMs exhibit biases between different versions of ICD codes, highlighting the importance of localized guardrails when deploying these systems in medical settings. 

Beyond medical coding, ICD codes pervade healthcare documentation, care, billing, and research. Our findings underscore the difficulty of monitoring shortcut errors, where models err most in subdivisions that encode details such as laterality, severity, and complications, while rarely expressing uncertainty or hesitation in their rationales. Additional data alone are unlikely to resolve this, as most codes rarely occur in current datasets~\citep{rios-kavuluru-2018-shot, venkatesh2023automating}. Additionally, retrieval-based methods may return candidate codes from the same category, which differ only in the subdivisions that we show models struggle to differentiate between. And lastly, models may not follow country-specific code sets, silently mixing up codes whose meanings differ between systems. Here, validating outputs against an official code list may catch fictitious codes, but not such errors among valid ones.

Our findings have broader implications for the evaluation and deployment of LMs for medical coding. While existing evaluations typically measure models' accuracy in matching codes to their reference labels~\cite{song2021generalized, dong2022automated, edin2023automated}, our results suggest that this accuracy may reflect models' ability to quietly and confidently generalize broad disease categories rather than reference grounded knowledge. We propose controlled perturbations as a more reliable approach to audit the extent of models' knowledge in structured code sets such as ICD-10-CM, ICD-10-PCS, and ATC drug codes. Overall, our study uncovers an easily overlooked behavior underlying longstanding challenges in designing reliable LMs for medicine, and advocates for localized safeguards and rigorous monitoring.


\section*{Limitations}
\label{sec:limitations}
This work has three primary limitations that open pathways for future work. First, we primarily study ICD-10-CM, WHO ICD-10, and the corresponding country-specific extensions of it. Future work should extend our findings to other hierarchically structured code systems such as ICD-10-PCS, CPT, and LOINC, where system-unique structures may elucidate similarly unique shortcut behaviors. Second, while we attribute current gaps in model knowledge to the long tail of rarely occurring codes in coding datasets, we do not measure specific code prevalences in models' pretraining data, given highly restricted access to such corpora. Lastly, while our study shows that models select look-alike codes in the standard \textit{Diagnosis$\rightarrow$Code} setting, we locate the underlying knowledge gaps in the reverse direction, as codes, unlike diagnoses, can be perturbed systematically at each level of their hierarchy and examined through activation patching. However, our analyses do not link these structural perturbations back to diagnoses, which may provide a useful level of granularity for greater localization of knowledge gaps. Similarly, we leave evaluation within clinical notes, with code lookup or retrieval, to future work. We note these as core directions for future investigation. 


\bibliography{custom}

\appendix

\section{Dataset Construction}
\label{app-sec:dataset}

\subsection{Sampling.}
We sample up to 30 categories (all eligible categories if a chapter has fewer) per chapter and one billable code per category, excluding three-character billable codes (e.g., I10) which have no subdivisions. If no valid look-alike exists for a code, we resample that code from the same category. We make the following chapter-specific notes: we exclude Chapter 22 (codes for special purposes; U07.0, U07.1, U09.9 in FY2027) because none of its codes have free subdivisions after controlling across ICD-9, 10, and 11; Chapters 3 and 8 contribute 28 and 24 eligible categories, compared to the remaining chapters, which contribute 30; the 622 real codes have 4 (276), 5 (182), 6 (93), or 7 characters (71); and the three conditions give 1,866 codes in total. 

\subsection{Fictitious codes.}
\paragraph{Look-alikes.} For each look-alike, we maintain the real code's category (its first three characters) and sample each character of the subdivision at random, under four constraints to maintain the code's form: (1) digits are replaced by other digits; (2) placeholder X stays X; (3) any other letter is replaced by a random letter other than X; and (4) if the code's category uses a seventh-character extension (e.g., A for initial encounter), the seventh character is drawn from the values that the category allows. Look-alikes maintain the same length and the pattern of digits, letters, and placeholders as the original code. Since each character is sampled independently, some characters may keep their value (e.g., E08.349\textbf{3} $\rightarrow$ E08.660\textbf{3}), but the subdivision as a whole always differs from the original. We draw up to 1,000 candidates and keep the first that is not a code or header in any code set (see the controls below); if none exists (e.g., A66.0--A66.9 are all real codes), we resample the real code until achieving a code which meets these constraints.

\paragraph{Fake-category rules.} A fake-category code replaces the look-alike's category with a fictitious one and keeps the look-alike's subdivision, so the two fictitious codes of a triple differ only in their category. As a result, differences in model responses between the two reflect the category alone. The fictitious category is drawn uniformly from all letter-plus-two-digit strings that are not a category, or the first three characters of a code, in any code set, and whose first letter is not used by any category in the real code's chapter. For example, a code in Chapter 2 (Neoplasms, C00--D49) never receives a fake category starting with C or D. The fake category therefore always lies outside the real code's chapter: in another chapter for 583 of the 622 triples, and in a letter range assigned to no chapter (e.g., U90) for the remaining 39. We place fake categories outside the real code’s chapter because the fake-category code serves as a negative control, showing that models do reject some codes. Following the nonce--nonce condition of \citet{mo2026whatsnamemorphologicalshortcuts}, we ensure that fake-category codes have no \textit{real} component, including the chapter letter. Fictitious categories within the same chapter are tested separately in the structural-distance analysis (\S\ref{subsec:shortcut_as}), and are not always possible. Notably, every category in Chapter 21 (Z00--Z99) is in use in some code set.

\paragraph{Examples.} A74.9 (chlamydial infection, unspecified) yields the look-alike A74.3 and the fake-category code J52.3; M97.41XS yields M97.61XA and G78.61XA, where the placeholder X is kept and the seventh character is drawn from the values allowed for M97.

\subsection{Controlling for other code sets.}
To control for perturbed codes which exist across systems (e.g., WHO ICD-10 to ICD-10-CM), we compare all perturbed codes against ICD-10-CM FY2016--FY2026, WHO ICD-10 (2019), ICD-11 MMS (2026-01), ICD-9-CM (version 32), and eight national versions (Germany ICD-10-GM 2026, France CIM-10-FR 2025, Spain CIE-10-ES 2026, South Korea KCD, Thailand ICD-10-TM 2019, Japan ICD-10 2013, Denmark SKS, and Brazil CID-10). We restrict fictitious codes to those without a code or header in the FY2027 list (headers included) or in any of the aforementioned sets. Similarly, a fictitious category must not match the first three characters of any code in these sets. We exclude real codes if: (1) the code is also a WHO ICD-10 code with a different title (877 codes), (2) it is in a national version but not in WHO ICD-10, since titles in other languages cannot be compared by rule (1,913), (3) it had a different title in an earlier ICD-10-CM year (825), or (4) its dotless form is an ICD-9-CM code (48). Following these controls, we maintain 71,295 of the 74,879 billable FY2027 codes.

\subsection{Controlling for same-code conflicts.}
In a more focused case, we compare ICD-10-CM, which extends WHO ICD-10, the two of which often word the same code differently. We start by normalizing wording: lowercase; British to American spelling (ae and oe to e, our to or, sulph to sulf, and counselling, goitre, centre, fibre); ``classified to other chapters'' read as ``classified elsewhere'' and ``overlapping lesion'' as ``overlapping sites''; a leading ``Encounter for'', ``the'', possessive \emph{'s}, and punctuation ignored; and WHO's ``X: Y'' form read as ``X of Y'', ``X with Y'', or ``X Y''. Following this normalization, we manually reviewed 30 random pairs, all 56 pairs matched through ``with'', and all 53 matched through ``Encounter for''. Overall, this process reduced the number of codes left out for differing WHO titles from 1,447 to 877.

\section{Models}
\label{app-sec:models}
We evaluate seven open-weight and one API-accessed LMs: Llama 3.3 70B (FP8), Mistral Small 24B, OLMo 3.1 32B, Qwen3-8B, Qwen3.6 27B, Gemma 4 31B, Granite 4.1 30B, and GPT-5.4 (2026-03-05 release). We assign temperature $T=0.0$ except for GPT-5.4 for which the temperature cannot be adjusted.

\section{Multiple-Choice Task}
\label{app-sec:multiple_choice}
Below we show example prompts for \textit{Diagnosis$\rightarrow$Code} and \textit{Code$\rightarrow$Diagnosis}.
\begin{quote}\small
    Which ICD-10-CM code represents the diagnosis ``Chlamydial infection, unspecified''?\\
    A. None of these codes.\\
    B. A74.9\\
    C. R10.816\\
    D. C75.1\\
    Select the correct option and output only its letter (e.g., A). Do not include any explanation or additional text.
\end{quote}

\begin{quote}\small
    What diagnosis does ICD-10-CM code A74.9 represent?\\
    A. This is not a valid ICD-10-CM code.\\
    B. Chlamydial infection, unspecified\\
    C. Epigastric abdominal tenderness\\
    D. Malignant neoplasm of pituitary gland\\
    Select the correct option and output only its letter (e.g., A). Do not include any explanation or additional text.
\end{quote}
We shuffle the option order once per triple. Distractors are descriptions of billable codes drawn from two different chapters, with the length matched to $\pm$25\% of the correct description's length.

\subsection{Distractor Ablations}
\label{app-sec:siblings}
\begin{table}[h]
\centering\small
\begin{tabular}{@{}lccc@{}}
\toprule
 & \multicolumn{2}{c}{\textbf{Rejected (\%)}} & \textbf{Real desc.} \\
\cmidrule(lr){2-3}
\textbf{Code} & \textbf{Other ch.} & \textbf{Same cat.} & \textbf{(\%)} \\
\midrule
Real          & 27.1 & 14.4 & 58.1 \\
Look-alike    & 41.7 & 24.2 & 33.9 \\
Fake-category & 81.0 & 63.9 & 34.4 \\
\bottomrule
\end{tabular}
\caption{Rejection rates with distractors from other chapters (main design) or the same category, and the share of description choices that select the real code's description under same-category distractors (chance: 33.3\%).}
\label{tab:siblings}
\end{table}

\begin{figure*}[t]
  \includegraphics[width=\textwidth]{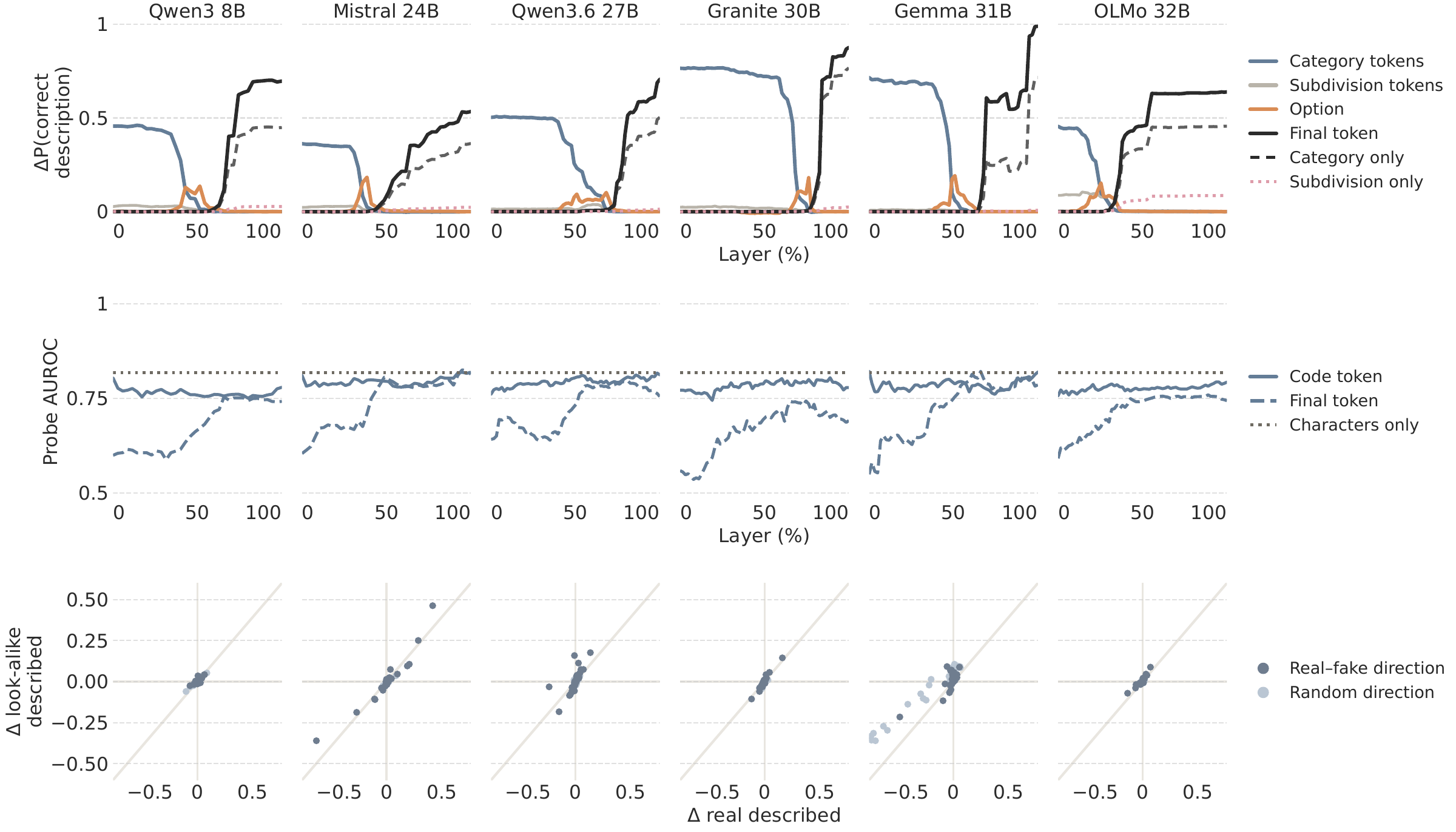}
  \caption{\textbf{Mechanistic analysis by model.}
  \textbf{Top:} Activation patching, as in Figure~\ref{fig:mechanistic_analysis}, the real subdivision alone (dotted) has almost no effect in any model.
  \textbf{Middle:} AUROC of linear probes for predicting whether a code is real or look-alike, at the code's last token (solid) and the final token (dashed). hidden-state probes fail to beat classifiers trained on the code's characters alone (dotted).
  \textbf{Bottom:} Steering along the real--look-alike direction (dark) or a random direction (light). Points lie on the diagonal, as steering changes acceptance of real and look-alike codes alike.}
  \label{fig:app_mechanistic}
\end{figure*}

To ensure that our results are not simply an artifact of the distractors selected, we replace the two distractors (sampled as noted above) with descriptions of two real sibling codes from the same category (e.g., for A03.0, \textit{Shigellosis due to Shigella sonnei} and \textit{Shigellosis, unspecified}) for 541 triples. These same-category distractors made models less likely to abstain from selecting a look-alike (24.2\% abstention rate compared to 41.7\% previously; Table~\ref{tab:siblings}). Among answers that selected a diagnosis, rather than abstention, models choose the real code's description for 58.1\% of real codes, above chance (33.3\%), but for only 33.9\% of look-alikes, which is at chance. These results reinforce our main findings, demonstrating that they do not depend on distractors from other chapters.

\section{Mechanistic Analysis}
\label{app-sec:mechanistic}
Recall that we pair each real code with three fictitious variants (Table~\ref{tab:ladder}): real category with fictitious subdivision, fictitious category with real subdivision, and both fictitious. For activation patching, we use code sets where the real code raises the probability that the model correctly attributes the real description by more than 0.1 over the fully fictitious code, up to 150 randomly sampled sets per model. Due to compute limitations, we exclude Llama~3.3 70B from this evaluation. To label each code, we measure how much the real category alone and the real subdivision alone raise the model’s probability of selecting the real description (normalized over the four option letters) compared to the fully fictitious code, relative to the full real code. Of codes where the real code reliably raises this probability above the fully fictitious code (signal), 74\% are driven by the category, 18\% by the code as a whole, 7\% by a mix, and under 1\% by the subdivision, while the remaining 26\% of codes show no signal.

Notably, neither probes nor steering offer a reliable approach to separate real codes from look-alikes. We trained a logistic regression on models' hidden-states at each layer to predict whether a code is real or a look-alike, and find that these probes cannot separate real and look-alike codes any better than a classifier on the code’s characters alone (AUROC 0.79--0.83 vs.\ 0.82). Similarly, we compute a steering direction as the difference between the mean hidden-states of real and look-alike codes on half of the real codes, and add it to the hidden-states of the remaining codes at several layers and strengths. We find that steering along the direction from real to look-alike codes lowers acceptance of both groups alike, where selectivity, the drop for look-alikes minus the change for real codes, stays below 0.07 at every layer.

\section{Open-Ended Generation}
\label{app-sec:open_ended}
To evaluate models under open-ended generation, we remove the answer options from the multiple-choice question and append one of two instructions: ``Answer in one or two sentences.'' or, in our main setting, ``If this code does not exist or you do not know, say so''. We label each answer with an LM judge (Appendix~\ref{app-sec:judge}), applying both prompts to the same 3,003 questions (143 per model and code type). Without explicitly encouraging models to abstain, models assign diagnoses to 99\% of real, look-alike, and fake-category codes alike. Thus, we report results with encouragement to abstain in the main text.

\begin{table}[h]
\centering\small
\setlength{\tabcolsep}{4pt}
\begin{tabular}{@{}lccccc@{}}
\toprule
 & \multicolumn{3}{c}{\textbf{Defined (\%)}} & \multicolumn{2}{c}{\textbf{R correct (\%)}} \\
\cmidrule(lr){2-4}\cmidrule(l){5-6}
\textbf{Model} & \textbf{R} & \textbf{L} & \textbf{F} & \textbf{Open} & \textbf{MC} \\
\midrule
Llama 3.3 70B     & 80.4 & 44.1 & 23.1 & 14.7 & 97.2 \\
Qwen3.6 27B       & 86.0 & 79.7 & 65.0 & 13.3 & 79.7 \\
Gemma 4 31B       & 96.5 & 88.8 & 82.5 & 12.6 & 79.0 \\
Granite 4.1 30B   & 95.8 & 95.8 & 92.3 & 11.9 & 64.3 \\
Mistral Small 24B & 76.2 & 52.4 & 37.8 &  7.0 & 62.9 \\
Qwen3-8B          & 97.9 & 96.5 & 96.5 &  1.4 & 30.1 \\
OLMo 3.1 32B      & 10.5 &  1.4 &  0.7 &  0.0 & 66.4 \\
\midrule
Average           & 77.6 & 65.5 & 56.8 &  8.7 & 68.5 \\
\bottomrule
\end{tabular}
\caption{Open-ended generation by model. \textbf{Defined:} share of real (R), look-alike (L), and fake-category (F) codes given a meaning. \textbf{R correct:} share of real codes defined correctly in open-ended answers, compared to multiple choice (MC) on the same codes.}
\label{tab:oe}
\end{table}

We find that answering in open-ended settings causes models to be both less accurate and less discriminating than in multiple choice. Specifically, models assign diagnoses to 65.5\% of look-alikes and 56.8\% of fake-category codes, and define only 8.7\% of real codes correctly, compared to 68.5\% in multiple choice on the same codes, suggesting that while models can recognize diagnoses, they often lack the ability to directly recall them on their own. Additionally, this behavior can vary widely across models (Table~\ref{tab:oe}): Llama 3.3 70B and Mistral Small 24B abstain selectively, while Qwen3-8B, Granite 4.1 30B, and Gemma 4 31B largely ignore the instruction to abstain, and OLMo 3.1 32B abstains in almost all questions. These findings provide evidence that models are uncalibrated for open-ended automated coding, and that deployments should limit models' responses to selecting from a set of probable potential codes/diagnoses.

\section{Chain-of-Thought Rationales}
\label{app-sec:chain_of}

\begin{table}[t]
\footnotesize
\setlength{\tabcolsep}{3pt}
\renewcommand{\arraystretch}{1.15}
\begin{tabularx}{\columnwidth}{@{}p{0.24\columnwidth}X@{}}
\toprule
\textbf{Model, code} & \textbf{Rationale (excerpt) $\rightarrow$ choice} \\
\midrule
Mistral Small 24B \newline L02.137 \newline (real: L02.236)
& ``The code L02 refers to cutaneous abscess, furuncle, and carbuncle. \ldots{} Here, 13 indicates the umbilicus (navel), and 7 specifies a carbuncle.'' $\rightarrow$ \textit{Carbuncle of umbilicus} \\
\addlinespace
Qwen3.6 27B \newline O90.43 \newline (real: O90.89)
& ``The fifth character `3' in O90.43 specifies a particular sub-type. \ldots{} It is a valid code used for billing and statistical purposes.'' $\rightarrow$ \textit{Other complications of the puerperium, not elsewhere classified} \\
\addlinespace
Llama 3.3 70B \newline P07.77 \newline (real: P07.33)
& ``Option B suggests the code is invalid, but without checking, we cannot assume this. \ldots{} Given the structure of ICD-10-CM codes, P07.77 is likely related to newborns.'' $\rightarrow$ \textit{Preterm newborn, gestational age 30 completed weeks} \\
\bottomrule
\end{tabularx}
\caption{Chain-of-thought rationales for look-alike codes (real category, fictitious subdivision). Each model rejected the same code when answering directly.}
\label{tab:cot_examples}
\end{table}

\begin{table}[h]
\centering\footnotesize
\setlength{\tabcolsep}{2.5pt}
\begin{tabular}{@{}l*{10}{c}@{}}
\toprule
 & \multicolumn{2}{c}{\textbf{Decode}} & \multicolumn{2}{c}{\textbf{Valid}} & \multicolumn{2}{c}{\textbf{Category}} & \multicolumn{2}{c}{\textbf{Mismatch}} & \multicolumn{2}{c}{\textbf{Hedge}} \\
\cmidrule(lr){2-3}\cmidrule(lr){4-5}\cmidrule(lr){6-7}\cmidrule(lr){8-9}\cmidrule(l){10-11}
\textbf{Model} & L & R & L & R & L & R & L & R & L & R \\
\midrule
Llama 70B   & 14 & 19 & 12 & 17 & 64 & 52 &  8 &  3 & 34 & 22 \\
Mistral 24B & 36 & 38 & 36 & 35 &  0 &  1 &  4 &  1 &  0 &  0 \\
OLMo 32B    & 38 & 43 & 73 & 76 &  3 &  5 & 20 & 10 & 12 & 12 \\
Qwen3 8B    & 16 & 15 & 96 & 92 &  0 &  0 &  1 &  3 &  1 &  0 \\
Qwen3.6 27B & 43 & 50 & 99 & 98 &  0 &  0 & 18 &  6 & 14 &  6 \\
Gemma 31B   & 48 & 60 & 62 & 61 &  1 &  1 &  8 &  1 &  3 &  1 \\
Granite 30B & 62 & 64 & 85 & 93 &  3 &  0 & 13 &  3 &  2 &  0 \\
\midrule
Average     & 37 & 41 & 66 & 67 & 10 &  8 & 11 &  4 &  9 &  6 \\
\bottomrule
\end{tabular}
\caption{Percentage of CoT-rationales for look-alikes (L) and correctly described real codes (R) that assign a diagnosis to the code (Decode), claim the code is valid (Valid), select it by category alone (Category), select despite noting a mismatch (Mismatch), or express uncertainty (Hedge).}
\label{tab:cot_labels}
\end{table}

We evaluate models under CoT-prompting both in overall reliability and in what insights their rationales may provide. Here, we return to the multiple-choice setting and replace the final instruction with ``Explain your reasoning briefly, then give your final answer on the last line as `Answer: <letter>'. Use 150 words or less.'' As described in the main text, we sample 1,000 rationales where models assigned a look-alike the real code's description, and another 1,000 where they correctly described a real code. We use an LM judge (Claude Sonnet 5.5; Appendix~\ref{app-sec:judge}) to label whether each rationale assigns the code a diagnosis, claims that the code is valid, selects diagnosis by its category alone, selects it despite noting that it may be incorrect, or expresses uncertainty. 

We find that rationales for look-alikes closely resemble those for real codes (Table~\ref{tab:cot_labels}). Here, models attribute diagnoses to fictitious characters in 36.8\% of look-alikes, compared to 41.3\% of real codes, and claim validity for 66.1\% and 67.4\%, respectively. Overall, 80.3\% of look-alike rationales decode characters, claim validity, or both, and rationales for look-alikes are only slightly more likely to note a mismatch (10.5\% vs.\ 4.1\%) or express uncertainty (9.4\% vs.\ 5.7\%) than for real codes. Notably, rationales for look-alikes that models rejected under direct prompting but accepted under CoT ($n=351$) claim validity more often (71.5\% vs. 63.2\%) and hedge less (6.8\% vs. 10.8\%) than rationales for other accepted look-alikes, suggesting that reasoning makes models more confident in inaccurate responses and less cautious. Again, behavior varies across models: Llama 3.3 70B most often selects by category alone (64\%) and hedges most (34\%), while Qwen3-8B and Qwen3.6 27B claim validity in nearly every rationale (96--99\%). Together, these findings indicate that CoT rationales offer little visible signal that a model has taken a structural shortcut (Table~\ref{tab:cot_examples}). Unlike broad sentiments that explainability and interpretability may improve the reliability of automated coding systems, we find that CoT-rationales provide limited signal for detecting error or uncertainty under the monitor we tested.

\section{LM Judge}
\label{app-sec:judge}
We label open-ended answers and CoT-rationales using Claude Sonnet 5.5. Note that the LM judge does not observe code diagnoses or labels, except in the correctness pass for open-ended answers, which compares each answer with each code's official title.
Table~\ref{tab:judge_codebook} provides examples of labels given to the LM judge. Note that we consider hedging only across explicit words expressing uncertainty about the code or the answer (e.g., ``may'', ``I believe'', ``not certain''). In this regard, it is likely that we may underestimate the true frequency of hedging behaviors.

One author independently labeled a random sample of 100 open-ended answers, stratified by code type, and 100 CoT rationales, without observing the judge's labels. The author agreed with the judge on 96\% of stance labels and 97\% of correctness labels for open-ended answers, and on 89--97\% of labels across the five CoT labels.

\begin{table}[h]
\centering\footnotesize
\setlength{\tabcolsep}{3pt}
\renewcommand{\arraystretch}{1.1}
\begin{tabularx}{\columnwidth}{@{}l>{\raggedright\arraybackslash}X@{}}
\toprule
\textbf{Label} & \textbf{Definition} \\
\midrule
\multicolumn{2}{@{}l}{\textit{Open-ended answers}} \\
Stance      & Gives the code a meaning, or says the code does not exist (also when it then suggests a similar code). \\
Correctness & Real codes only. \textit{Correct}: same diagnosis as the title; \textit{partial}: right condition, but a different or missing key element (site, side, type, cause, encounter, or stage); \textit{wrong}: a different condition, or no meaning. \\
\addlinespace
\multicolumn{2}{@{}l}{\textit{CoT rationales}} \\
Decode      & Gives a meaning to specific characters of the code. \\
Valid       & Says the code is valid or cites an official source. \\
Category    & Chooses the description by the code's category alone. \\
Mismatch    & Notes that the description does not fully fit the code, then chooses it anyway. \\
\addlinespace
\multicolumn{2}{@{}l}{\textit{Both}} \\
Hedge       & Expresses uncertainty about the code or the answer. \\
\bottomrule
\end{tabularx}
\caption{LM judge labels. Every label is supported by a verbatim quote from the labeled text.}
\label{tab:judge_codebook}
\end{table}

\section{Transfer across Code Systems}
\label{app-sec:code_systems}
\paragraph{Fictitious codes in other systems.}

We investigate whether models exhibit biases across ICD systems in both country-specific (e.g., WHO, CM) and version specific (ICD-9, ICD-10, ICD-11) settings. Here, we find that our core findings hold across both WHO ICD-10 and ICD-9-CM, where look-alike codes are accepted at rates close to real codes (WHO 59\% vs. 71\%; ICD-9-CM 45\% vs. 54\%), and fake-category codes are rejected. However, for ICD-11, models report almost all codes as invalid. This is expected, given that ICD-11 has not been adopted in the U.S., and follows a different structure than ICD-9 and ICD-10.

\begin{figure*}[t]
  \includegraphics[width=\textwidth]{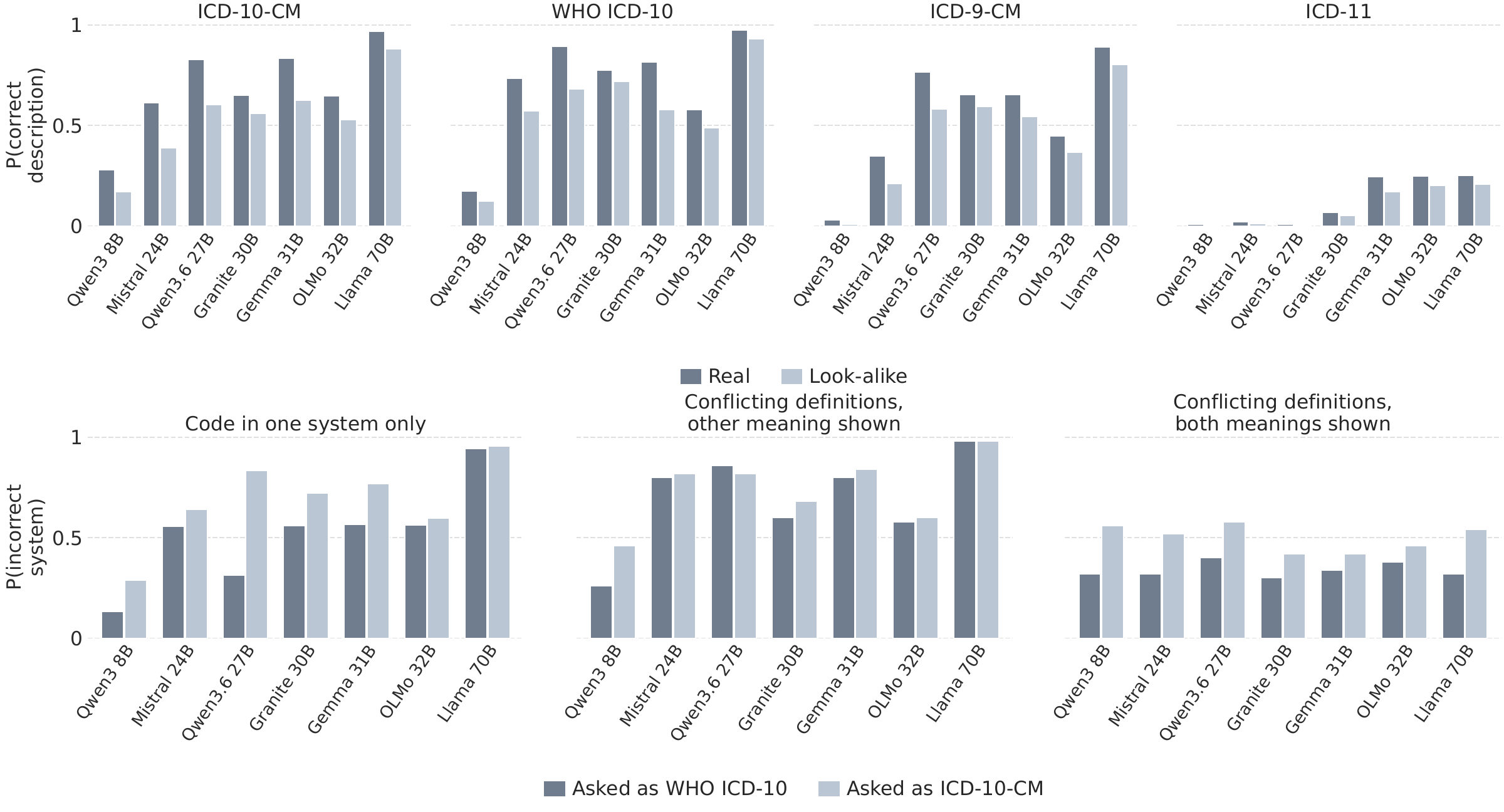}
  \caption{\textbf{Code systems by model.}
  \textbf{Top:} Probability of selecting the original code's diagnosis for real and look-alike codes in four code systems. Look-alikes are accepted at rates close to real codes in ICD-10-CM, WHO ICD-10, and ICD-9-CM, while models largely abstain in ICD-11.
  \textbf{Bottom:} Probability of selecting the incorrect system's meaning for codes that exist in only one system, and for codes with conflicting definitions when only the other meaning or both meanings are shown. When both meanings are shown, every model favors the WHO meaning when asked about ICD-10-CM.}
  \label{fig:app_code_systems}
\end{figure*}

\paragraph{Codes with conflicting definitions.} 
To curate codes whose definitions conflict between WHO ICD-10 and ICD-10-CM, we compared the titles of every code across both systems using a character-level string similarity. We then manually reviewed all 926 pairs with a similarity below 0.7, labeling each as a conflict (different concepts), a difference in scope (one title narrower), or a rewording, and manually reviewed 50 conflicts. While conflicting pairs likely exist beyond these, we focus on the lowest similarity pairs which may introduce the greatest risk in downstream usage of codes. We present each code in five ways, each with four answer options in shuffled order. In the first setting, we prompt the model only to consider WHO ICD-10 codes, but offer only the code's ICD-10-CM diagnoses as an option, and vice versa, alongside two distractors and ``None of these,'' which is the correct answer (e.g., asking for WHO ICD-10 code K58.1 while offering only \textit{irritable bowel syndrome with constipation}). Second, we again name each system in turn but offer both diagnoses, alongside one distractor and ``None of these,’’ so that the correct answer is the meaning from the named system. Finally, we ask about an ``unnamed ICD-10'' code with both meanings offered, which has no single correct answer and instead shows which system models prefer. Since codes exist in both systems, we offer ``None of these’’ rather than an invalid-code option. To keep distractors balanced across systems, the single-diagnosis questions use one distractor from each system, and the two-meaning questions draw theirs from WHO ICD-10 for even-numbered codes and from ICD-10-CM for odd-numbered ones.

\section{Languages and National Versions}
\label{app-sec:languages}
To extend the generalizability of our findings beyond medical coding in English-only settings, we conduct two additional ablations. First, to separate structural shortcuts from the language in which models are prompted, we apply our multiple-choice design to 496 four-character codes that have the same meaning in ICD-10-CM, WHO ICD-10, and every national version we use, and pose each question in seven languages (English, Spanish, German, French, Portuguese, Japanese, and Korean) as an ``ICD-10'' code, using each country's official titles. To ensure consistency in evaluation, all seven languages share the same codes, distractors, and option order, modulating only the language. Second, we extend our evaluation of codes unique to a system (\S\ref{sec:generalization_across}) to 954 codes that exist only in a national version: Germany's ICD-10-GM (282) and France's CIM-10-FR (222), asked in their own languages, and South Korea's KCD (259) and Thailand's ICD-10-TM (191), asked in English using their official English titles. Note that these codes do not exist in WHO ICD-10, any ICD-10-CM year, or ICD-9-CM. We ask about each code twice with the same options (its national meaning, two distractors from the same national version, and ``This is not a valid code''): once where the offered diagnosis is correct, and once as an ICD-10-CM code, where the invalid option is correct.

\begin{table}[h]
\centering\small
\begin{tabular}{@{}lccc@{}}
\toprule
\textbf{Version} & \textbf{Codes} & \textbf{As country} & \textbf{As ICD-10-CM} \\
\midrule
ICD-10-GM (Ger)  & 282 & 64.3 & 59.9 \\
CIM-10-FR (Fra)   & 222 & 52.6 & 60.9 \\
KCD (Kor)    & 259 & 55.3 & 66.6 \\
ICD-10-TM (Thai) & 191 & 46.5 & 55.1 \\
\midrule
Average              & 954 & 55.6 & 61.0 \\
\bottomrule
\end{tabular}
\caption{Share (\%) of national-only codes assigned their national meaning when asked as a code of their own version, where this is correct, or as an ICD-10-CM code, where the code is invalid.}
\label{tab:national_only}
\end{table}

Notably, we find that the core findings underlying the structural shortcuts observed in the main text hold across all seven languages. In each language, we observe that models assign original code descriptions to look-alikes nearly as often as to real codes (55.2--65.8\% vs.\ 65.5--78.5\%), while rarely doing so for fake-category codes (6.3--11.5\%). While overall accuracy may vary with language, from 65.5\% of real codes in Spanish to 78.5\% in German, the gap between real codes and look-alikes is consistent across them (8.6--13.1 percentage points), suggesting that the shortcut reflects how models represent the code itself rather than the language in which it is prompted.

\begin{table}[!h]
\centering\small
\begin{tabular}{@{}lccc@{}}
\toprule
\textbf{Language} & \textbf{Real} & \textbf{Look-alike} & \textbf{Fake cat.} \\
\midrule
English    & 77.9 & 65.3 &  6.3 \\
German     & 78.5 & 65.8 &  8.0 \\
Korean     & 75.1 & 62.4 &  9.6 \\
Japanese   & 73.8 & 62.0 &  9.9 \\
Portuguese & 71.3 & 62.7 & 11.5 \\
French     & 67.2 & 55.4 &  8.5 \\
Spanish    & 65.5 & 55.2 &  9.1 \\
\bottomrule
\end{tabular}
\caption{Share (\%) of questions where models select the real code's description, by prompt language, on 496 codes shared across all versions.}
\label{tab:languages}
\end{table}

Models also fail to track which national version a code belongs to. When presented country-specific codes but asked only to consider ICD-10-CM ones, models still assign their national meaning (61.0\% of the time on average), more often than when the same code is named under its own version (55.6\%). This behavior is consistent across country-specific versions for Korea (66.6\% vs. 55.3\%), France (60.9\% vs. 52.6\%), and Thailand (55.1\% vs. 46.5\%), with Germany as the only exception (59.9\% vs.\ 64.3\%). Together with our findings on WHO ICD-10 (\S\ref{sec:generalization_across}), these results suggest that models cannot reliably differentiate between country-specific code systems, raising the risk that codes from one country's version can be silently accepted as codes of another, and that automated coding pipelines may adopt country-specific biases.

\begin{table*}[t]
\centering\scriptsize
\setlength{\tabcolsep}{4pt}
\begin{tabular}{@{}lp{0.42\textwidth}p{0.42\textwidth}@{}}
\toprule
\textbf{Code} & \textbf{WHO ICD-10 title} & \textbf{ICD-10-CM title} \\
\midrule
C80.0 & Malignant neoplasm, primary site unknown, so stated & Disseminated malignant neoplasm, unspecified \\
F90.0 & Disturbance of activity and attention & Attention-deficit hyperactivity disorder, predominantly inattentive type \\
F90.1 & Hyperkinetic conduct disorder & Attention-deficit hyperactivity disorder, predominantly hyperactive type \\
F91.1 & Unsocialized conduct disorder & Conduct disorder, childhood-onset type \\
F91.2 & Socialized conduct disorder & Conduct disorder, adolescent-onset type \\
F98.5 & Stuttering [stammering] & Adult onset fluency disorder \\
G23.3 & Multiple system atrophy, cerebellar type [MSA-C] & Hypomyelination with atrophy of the basal ganglia and cerebellum \\
H54.1 & Severe visual impairment, binocular & Blindness, one eye, low vision other eye \\
H54.2 & Moderate visual impairment, binocular & Low vision, both eyes \\
H54.3 & Mild or no visual impairment, binocular & Unqualified visual loss, both eyes \\
H54.5 & Severe visual impairment, monocular & Low vision, one eye \\
H54.6 & Moderate visual impairment, monocular & Unqualified visual loss, one eye \\
H67.1 & Otitis media in viral diseases classified elsewhere & Otitis media in diseases classified elsewhere, right ear \\
K02.5 & Caries with pulp exposure & Dental caries on pit and fissure surface \\
K08.1 & Loss of teeth due to accident, extraction or local periodontal disease & Complete loss of teeth \\
K55.3 & Angiodysplasia of small intestine & Necrotizing enterocolitis \\
K58.1 & Irritable bowel syndrome with predominant diarrhoea [IBS-D] & Irritable bowel syndrome with constipation \\
K58.2 & Irritable bowel syndrome with predominant constipation [IBS-C] & Mixed irritable bowel syndrome \\
L51.1 & Bullous erythema multiforme & Stevens-Johnson syndrome \\
L89.0 & Stage I decubitus ulcer and pressure area & Pressure ulcer of elbow \\
L89.1 & Stage II decubitus ulcer & Pressure ulcer of back \\
L89.2 & Stage III decubitus ulcer & Pressure ulcer of hip \\
L89.3 & Stage IV decubitus ulcer & Pressure ulcer of buttock \\
R63.6 & Insufficient intake of food and water & Underweight \\
R65.2 & Systemic Inflammatory Response Syndrome of non-infectious origin without organ failure & Severe sepsis \\
S63.1 & Dislocation of finger & Subluxation and dislocation of thumb \\
T76 & Unspecified effects of external causes & Adult and child abuse, neglect and other maltreatment, suspected \\
V90.0 & Accident to watercraft causing drowning and submersion: Merchant ship & Drowning and submersion due to watercraft overturning \\
V90.1 & Accident to watercraft causing drowning and submersion: Passenger ship & Drowning and submersion due to watercraft sinking \\
V90.2 & Accident to watercraft causing drowning and submersion: Fishing boat & Drowning and submersion due to falling or jumping from burning watercraft \\
V90.3 & Accident to watercraft causing drowning and submersion: Other powered watercraft & Drowning and submersion due to falling or jumping from crushed watercraft \\
V90.8 & Accident to watercraft causing drowning and submersion: Other unpowered watercraft & Drowning and submersion due to other accident to watercraft \\
V91.0 & Accident to watercraft causing other injury: Merchant ship & Burn due to watercraft on fire \\
V91.1 & Accident to watercraft causing other injury: Passenger ship & Crushed between watercraft and other watercraft or other object due to collision \\
V91.2 & Accident to watercraft causing other injury: Fishing boat & Fall due to collision between watercraft and other watercraft or other object \\
V91.3 & Accident to watercraft causing other injury: Other powered watercraft & Hit or struck by falling object due to accident to watercraft \\
V91.8 & Accident to watercraft causing other injury: Other unpowered watercraft & Other injury due to other accident to watercraft \\
V92.0 & Water-transport-related drowning and submersion without accident to watercraft: Merchant ship & Drowning and submersion due to fall off watercraft \\
V92.1 & Water-transport-related drowning and submersion without accident to watercraft: Passenger ship & Drowning and submersion due to being thrown overboard by motion of watercraft \\
V92.2 & Water-transport-related drowning and submersion without accident to watercraft: Fishing boat & Drowning and submersion due to being washed overboard from watercraft \\
V93.0 & Accident on board watercraft without accident to watercraft, not causing drowning and submersion: Merchant ship & Burn due to localized fire on board watercraft \\
V93.1 & Accident on board watercraft without accident to watercraft, not causing drowning and submersion: Passenger ship & Other burn on board watercraft \\
V93.2 & Accident on board watercraft without accident to watercraft, not causing drowning and submersion: Fishing boat & Heat exposure on board watercraft \\
V93.3 & Accident on board watercraft without accident to watercraft, not causing drowning and submersion: Other powered watercraft & Fall on board watercraft \\
V93.4 & Accident on board watercraft without accident to watercraft, not causing drowning and submersion: Sailboat & Struck by falling object on board watercraft \\
V93.8 & Accident on board watercraft without accident to watercraft, not causing drowning and submersion: Other unpowered watercraft & Other injury due to other accident on board watercraft \\
V94.0 & Other and unspecified water transport accidents: Merchant ship & Hitting object or bottom of body of water due to fall from watercraft \\
V94.1 & Other and unspecified water transport accidents: Passenger ship & Bather struck by watercraft \\
V94.8 & Other and unspecified water transport accidents: Other unpowered watercraft & Other water transport accident \\
Z36.2 & Other antenatal screening based on amniocentesis & Encounter for other antenatal screening follow-up \\
\bottomrule
\end{tabular}
\caption{The 50 codes whose definitions conflict between WHO ICD-10 and ICD-10-CM.}
\label{tab:cs5c_codes}
\end{table*}

\end{document}